\documentclass{iopjournal}

\usepackage{indentfirst}
\usepackage{amsmath}
\usepackage{textcomp}

\begin{document}

\articletype{Paper} 

\title{A robust and efficient vehicle velocity estimation pipeline based on short-term memory with object simplification}

\author{Jiuxuan Tang$^1$\orcid{0000-0000-0000-0000}, Jingli Liu$^2$\orcid{0000-0000-0000-0000} and Kezhou Yang$^{1,*}$\orcid{0000-0000-0000-0000}}

\affil{$^1$CES, The Hong Kong University of Science and Technology 
(Guangzhou), Guangzhou, 511453, China}

\affil{$^2$Microelectronics Thrust, The Hong Kong University of Science and Technology 
(Guangzhou), Guangzhou, 511453, China}

\affil{$^*$Author to whom any correspondence should be addressed.}

\email{ kezhouyang@hkust-gz.edu.cn}

\keywords{magnetic tunnel junction, neuromorphic sensing, motion perception, vehicle velocity estimation, illumination robustness, stochastic switching}

\begin{abstract}
Neuromorphic computing offers an energy-efficient route for processing temporal information, and has been applied widely, especially in situations where encoding and decoding temporal information are needed. However, its potential in motion perception is yet to be fully discovered and conventional methods such as optical flow usually require huge computing power and fail under changing illumination, making implementation on edge devices difficult. To solve this bottleneck, we have designed a perception pipeline that includes a YOLO detector, a short-term memory layer and a Hybrid-m neural network, whose stages can be trained separately on different datasets. The mechanism and capacity of short-term memory on motion encoding are tested on a series of Moving-MNIST-based datasets, revealing the advantages of short-term memory in processing temporal and spatial information: the encoder classifies motion direction with 99.75\% accuracy, and removing the short-term memory collapses it ($11\times$). Further, we confirm that this pipeline produces robust results in regressing the radial and tangential velocity of vehicles under illumination shifts and sensor noise in driving scenes: radial MAE degrades by 70--119\% where optical flow degrades by over 400\%, and the tangential estimate stays immune; system-wide, the pipeline reduces energy by 75\% and parameters by 47\% relative to the optical-flow baseline.
\end{abstract}

\section{Introduction}
\label{sec:introduction}

Deep learning has advanced rapidly over the past decade and now underpins applications in computer vision~\cite{he2016}, medical diagnosis~\cite{esteva2017} and scientific discovery~\cite{jumper2021}. As the volume and dimensionality of the data being processed grow, however, the power and energy cost of computation has become a bottleneck, most acutely on edge systems where hardware resources are limited~\cite{strubell2019}. The human brain performs comparable tasks at a small fraction of this cost~\cite{attwell2001}, which motivates neuromorphic computing: the construction of efficient AI systems that imitate the function and structure of biological brains~\cite{schuman2022}. The power advantage of the brain is attributed to its spiking behaviour, which enables event-driven computing~\cite{schuman2022}. Inspired by this mechanism, spiking neural networks (SNNs) have been proposed; they encode and transmit information as sparse spike events and therefore offer a similar advantage in power consumption~\cite{roy2019}. Dedicated CMOS-based platforms such as TrueNorth~\cite{merolla2014}, Loihi~\cite{davies2018} and SpiNNaker~\cite{furber2016} realise this event-driven paradigm in silicon. Meanwhile, novel devices such as magnetic tunnel junctions (MTJs), due to the similarity in underlying mechanisms, offer one-to-one correspondence between neurons or synapses in algorithm models and devices~\cite{Grollier2020,vincent2015}, which shows a promising way to further improve the hardware system in area and power efficiency. Together, these algorithmic and hardware advances point towards AI systems that are simultaneously high-performance and energy-efficient.

Neuromorphic computing can benefit a wide range of applications. Autonomous driving is a representative example: it requires highly efficient motion and velocity perception from visual signals on resource-constrained edge systems. Reliable estimation of the radial and tangential velocities of surrounding vehicles is a fundamental capability for autonomous-driving functions such as trajectory prediction, collision avoidance and path planning~\cite{janai2020}.
The dominant approach is optical flow. It ranges from variational formulations~\cite{HORN1981185,Lucas1981} to learned models such as RAFT~\cite{Teed2020} and computes motion from pixel-intensity gradients. It therefore breaks when illumination or sensor noise changes pixel values independently of physical motion: a vehicle entering a tunnel, headlight glare, or shadows can degrade flow estimates by hundreds of percent. Optical flow is also computationally demanding, which makes real-time implementation on edge devices difficult.
Efforts have been made to address these limitations. Training-time augmentation improves robustness by exposing the model to varied illumination conditions, whereas illumination-invariant features are designed to reduce sensitivity to photometric changes~\cite{surveyofdataaugumentation,Kovesi1999}. Nevertheless, both approaches still operate on intensity images and retain an underlying dependence on brightness. Event cameras asynchronously report pixel-level brightness changes as events, thereby avoiding redundant processing of static intensity information~\cite{Gallego2022}. However, they require dedicated sensor hardware and can become noisy or information-poor under low-light and low-texture conditions.
All these approaches share the same first step: photons are converted into an intensity signal, and motion is computed from that signal.

Here, we propose a YOLO-assisted short-term-memory motion-perception pipeline for robust vehicle velocity estimation, which can be readily implemented with magnetic tunnel junctions (MTJs). YOLO detection provides spatial localisation and simplifies the input structure, the short-term-memory layer converts inter-frame overlap into a motion feature map, and a lightweight convolutional network regresses the radial and tangential velocity components. We implement this mechanism with an MTJ array whose thermally modulated stochastic switching provides the required memory and encoding dynamics.
Evaluation on Blender14k shows that the proposed pipeline remains robust where optical flow fails: under extreme illumination shifts and pixel-level noise, its radial error degrades by 70--119\% where RAFT degrades by over 400\%, and the tangential estimate is nearly unaffected. The encoding is efficient by construction---the short-term-memory layer activates sparsely and adds no neural-network parameters---yielding a 75\% reduction in energy and a 47\% reduction in parameter count relative to the optical-flow baseline.

The principal contribution of this work is a motion-perception pipeline that combines short-term-memory encoding with YOLO-based input simplification; MTJ devices provide an efficient physical implementation of the encoder.

\begin{enumerate}
\item A short-term-memory motion-encoding mechanism that represents inter-frame overlap and displacement without relying on brightness constancy, implemented through the thermal dynamics of MTJ devices.
\item A YOLO-based input-simplification strategy that converts complex vehicle appearances into solid, axis-aligned rectangular inputs, which match the optimal input regime of the short-term-memory encoder.
\item A modular training scheme in which the detector, encoder and regressor are trained independently on different datasets, so that a weakness identified in any single stage can be corrected by retraining that stage alone.
\item Robust velocity estimation under illumination shifts and sensor noise, with substantially smaller degradation than the RAFT baseline.
\item Efficient system operation enabled by sparse motion features and a lightweight regressor, yielding lower GPU energy consumption and fewer neural-network parameters than the optical-flow baseline.
\end{enumerate}

The remainder of this paper is organised as follows.
Section~\ref{sec:method} presents the method: the motion-encoding model, the short-term-memory motion-encoding mechanism, the MTJ implementation as its physical realisation, the datasets, the network architecture, the experimental setup, the evaluation metrics, and the energy--latency estimation.
Section~\ref{sec:results} reports the results: Moving-MNIST principle validation and shape/stripe ablations, in-domain and out-of-domain evaluation on Blender14k, efficiency analysis, and a simulation-to-reality demonstration.
Section~\ref{sec:discussion} discusses the paradigm, the sources of the robustness, the application value, and the limitations, and Section~\ref{sec:conclusion} concludes.

\section{Method}
\label{sec:method}

The full pipeline functions as a regressor of radial and tangential velocity for each detected vehicle through consecutive frames.
It comprises three stages: YOLO detection and pre-localisation, MTJ-based motion encoding, and velocity regression by a convolutional network.

\subsection{Motion-encoding model}
\label{sec:model}

Our motion-encoding model uses an internal state to retain information from recent inputs and to modulate the probability of an output event, in the spirit of short-term-memory models in neuromorphic hardware~\cite{liu2025human}. This state-dependent response provides the temporal memory required to convert consecutive input frames into a motion-sensitive representation and can be readily realised by MTJs.
We implement this model using a stochastic magnetic tunnel junction (MTJ), whose thermally modulated switching dynamics provide the required state update and readout behaviour.

\subsection{Short-term-memory motion encoding}
\label{sec:motionenc}

Building on this model, we use short-term memory~\cite{liu2025human} to encode how object locations change between two consecutive frames. The internal state retains the influence of earlier input activity, so that the response to the current frame depends on the ordered frame history.
Each pixel site is read out through a differential channel that pairs a memory-carrying unit with a memory-free reference; subtracting the two responses separates the history-dependent component from the response to the current input alone (Fig.~\ref{fig:device}a). Two consecutive frames are aligned and presented to the encoder array. A site registers an output only when the memory-carrying unit responds to the second frame while the reference unit does not, so the array directly reports where the two frames overlap and how far the object has moved. The resulting motion feature map is sparse and graded, and its activation level tracks the inter-frame displacement of objects (Fig.~\ref{fig:device}d, right). In our physical implementation, the memory-carrying and reference roles are realised by heat-sensitive and heat-insensitive MTJs, respectively (Section~\ref{sec:mtjimpl}).

However, real-world driving scenes deviate from this idealised picture.
Even small variations in pixel RGB values across frames perturb the switching probability, producing a noisy activation map that substantially raises the data volume and diversity required to train the downstream convolutional decoder.
To mitigate this, we adopt a pre-localisation strategy based on YOLOv11n.
A detected vehicle is enclosed by a bounding box, and the entire frame is binarized---pixels inside the box are set to high, pixels outside to low---so that the encoder array receives a clean binary input.

After processing both frames, the encoder array outputs a sparse, graded motion feature map whose active sites correspond to inter-frame object overlap; this map serves as the motion-sensitive feature representation fed to the regression network of Section~\ref{sec:arch}.

\subsection{MTJ implementation}
\label{sec:mtjimpl}

Our stochastic neuron is based on a magnetic tunnel junction device. The fabrication process and device characteristics follow our previous work~\cite{liu2025human}. The device is a CoFeB/MgO/CoFeB magnetic tunnel junction patterned into a nanopillar, and its detailed multilayer stack, fabrication process, and measured characteristics are reported there.

\begin{figure}[htbp]
\centering
\includegraphics[width=\textwidth]{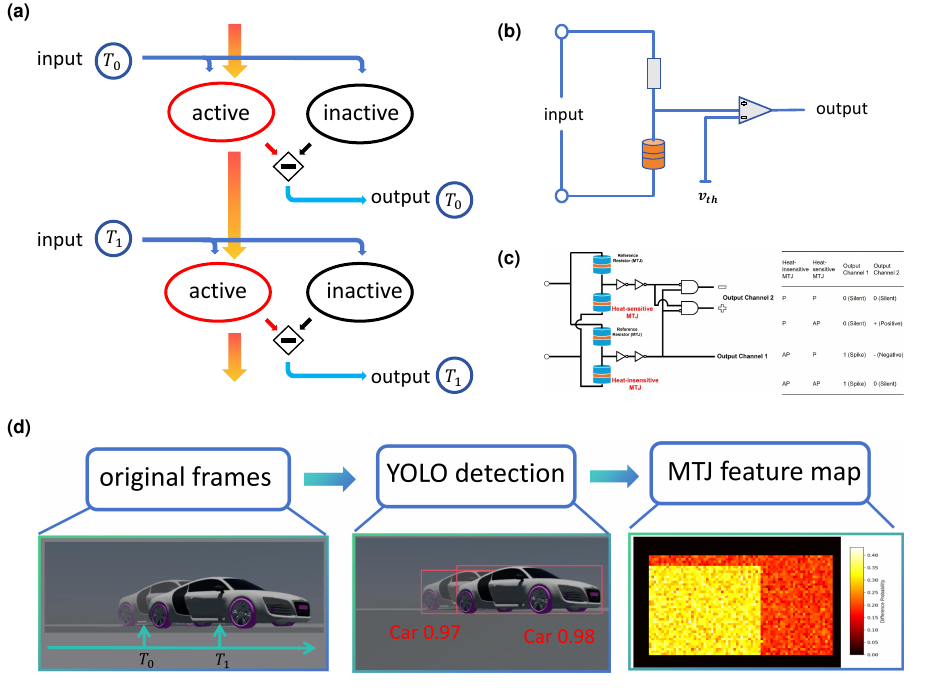}
\caption{MTJ-based motion sensing for velocity estimation. \textbf{a}, Schematic of the short-term-memory motion encoding. The active unit is memory-carrying and the inactive unit is memory-free; the short-term memory passes down and dies down, as denoted by the fading colour of the red--orange arrow. \textbf{b}, The MTJ-based stochastic neuron: the comparator circuit translates stochastic switching into firing pulses whose probability depends on the thermal state. \textbf{c}, Differential readout channel pairing a heat-sensitive and a heat-insensitive MTJ; subtracting the two outputs differentiates firing caused by inter-frame thermal accumulation from firing caused by the input pulse alone. \textbf{d}, The proposed perception pipeline applied to a car moving to the right. The three stages, from left to right, show two superimposed consecutive frames ($T_0$, $T_1$); the same pair after YOLO pre-localisation, with the detected bounding boxes and their confidences overlaid; and the motion feature map produced by the MTJ differential-neuron array.}
\label{fig:device}
\end{figure}

The function layer of an MTJ consists of a free magnetic layer and a pinned magnetic layer separated by an oxide tunnel barrier.
The magnetization of the free layer can be reoriented by external stimuli, while that of the pinned layer remains fixed.
The device state is determined by the relative orientation of the two magnetizations: the parallel (P) configuration yields low resistance and low energy level, and the antiparallel (AP) configuration yields high resistance and a high energy state.
When a current is injected, spin torque acts on the free layer magnetic moment and induces probabilistic magnetization switching between the P and AP states.
By incorporating the MTJ into a comparator circuit (Fig.~\ref{fig:device}b), we transfer this switching behaviour into a neuronal firing process.
During the switching process, the applied current inevitably generates Joule heat, resulting in enhanced thermal fluctuations which enable thermal information to be encoded in the modulated switching probability.
This behavior produces the required short-term memory.
To more efficiently utilize the information provided by the neuronal short-term memory, a differential readout channel pairs a heat-sensitive device with a heat-insensitive reference to separate this history-dependent response from the response to the input pulse alone (Fig.~\ref{fig:device}c).
Both receive the same input voltage (set to $0.835$\,V based on experimental calibration, placing the MTJ at its optimal operating point for thermal sensitivity) and are reset to the P state at the start of each time step.
The heat-sensitive MTJ accumulates Joule heat over consecutive frames---its $x_{0}$ shifts and its switching probability reflects inter-frame input history---while the heat-insensitive MTJ experiences negligible thermal modulation and serves as a static baseline.
Subtracting the two outputs directly encodes whether the corresponding pixel site has received current in both frames.

The temperature-dependent switching probability and the thermal-relaxation dynamics of the device were characterised in our previous work~\cite{liu2025human}, and the measurements are reproduced in the supplementary material (Fig.~S1): the baseline switching probability shows a typical sigmoid relation, and under a pump--probe scheme the sigmoid midpoint $x_{0}$---the sole state variable representing device temperature---shifts leftward as the Joule heating of a pre-pulse increases and recovers rightward as the cooling delay grows. The state-evolution parameters extracted from those measurements are used for all MTJ-based network simulations in this work.

\subsection{Dataset}
\label{sec:dataset}

\subsubsection{Principle analysis: Moving MNIST}
\label{sec:movingmnist}

We construct a minimal motion-perception benchmark to examine the influence of input structure on the motion encoding, using a Moving-MNIST-style stimulus set. Each stimulus is a moving shape rendered on a $28 \times 28$ grid. The shape moves between two frames, and the frame pair is passed through the short-term-memory encoder to produce a motion feature map, which is fed to a downstream task-specific readout. The benchmark is administered in two stages. In the first stage, shapes are displaced in one of four cardinal directions (up, down, left, right) at equal step sizes, and the task is to classify the direction of motion---a test of whether the motion feature map encodes directional information at all. In the second stage, shapes undergo horizontal displacement, with the displacement uniformly sampled as integers from $[-5, +5]$, and the task is to regress the displacement magnitude---a direct analogue of velocity estimation.

Then a position-symmetric control dataset is built to further probe the directional information in the motion feature map, which could in principle originate either from the physical time-asymmetry of the thermal encoding (frame~1 heats, frame~2 probes) or from the spatial position of the overlap region: when a shape moves right, the overlap is shifted right relative to the canvas, and a convolutional classifier could learn this positional cue instead of any true directional encoding. To eliminate this confound, we construct a control dataset in which the positional cue is removed by construction. On a $56 \times 56$ region, a white rectangle is displaced horizontally or vertically by an even number of pixels $d \in \{2, 4, \dots, 22\}$, with the two frames placed so that the overlap region is \emph{centred on the midline} ($x=28$ for horizontal motion, $y=28$ for vertical motion). Therefore the overlap region of a left-moving pair is pixel-identical to that of a right-moving pair with the same displacement (and likewise for up/down); the AND feature consequently carries \emph{no} directional information by construction. To further probe generalization, the rectangle is drawn at four sizes ($16$, $20$, $24$, $28$ pixels) and at line positions spaced by 2\,px within each size, yielding 2{,}800 unique samples. Validation is performed on (size, line) combinations never seen in training. The same four-way classifier is trained on the AND feature map (software overlap baseline) and on the motion feature map, under identical conditions (Section~\ref{sec:mmresults}).

\subsubsection{YOLO detection and pre-localisation}
\label{sec:yolo}

Given that YOLO is a powerful and mature object detection algorithm whose bounding-box predictions match the rectangular mask in the Moving\_MNIST dataset, we trained a YOLOv11n detector~\cite{Jocher2023} that localises vehicles in the first frame and produces per-vehicle bounding-box crops.
Each crop pair---the same spatial region extracted from both frames---is binarized: pixels inside the bounding box are set to high, pixels outside to low, and the binary values are mapped to 0\,V and 0.835\,V as established in Section~\ref{sec:mtjimpl}.
This binarization filters out the redundant switching-probability variation caused by small RGB fluctuations and supplies the encoder array with a clean, object-driven input.

\subsubsection{Blender14k benchmark}
\label{sec:blender}

As the dataset BDD100k~\cite{Yu2020} on which the YOLO model is trained is not suitable for the evaluation of the pipeline, where angles and velocities should be precisely annotated, we developed Blender14k,  a synthetic benchmark built with the Blender physics-based rendering engine, which provides exact per-frame object coordinates and lets the illumination parameter $\mathcal{I}$ be varied independently of geometry and motion . The in-domain (ID) set samples $14$ camera azimuthal angles covering a forward-facing arc of $\pm150^\circ$ and $5$ object depths spanning approximately $10$--$30$\,m; at each of the $70$ viewpoint--depth combinations, $200$ samples are generated with the vehicle moving at a speed drawn uniformly from $10$--$33$\,m\,s$^{-1}$ over a $50$\,ms step (matching a $20$\,fps capture rate), yielding $14{,}000$ frame pairs ($28{,}000$ rendered images). Scene illumination is randomized in $[0.3,\,0.8]$ during generation.

\subsubsection{Perturbation evaluation protocols}
\label{sec:perturb}

To quantify the robustness of the motion encoder beyond nominal illumination, we subject this pipeline to six perturbation conditions spanning two categories: two global illumination shifts and four pixel-level noise types. All perturbations are applied to the input frames prior to YOLO detection, so that the evaluation reflects end-to-end degradation, including perturbation-induced drift in bounding-box quality.

\begin{figure}[htbp]
\centering
\includegraphics[width=\textwidth]{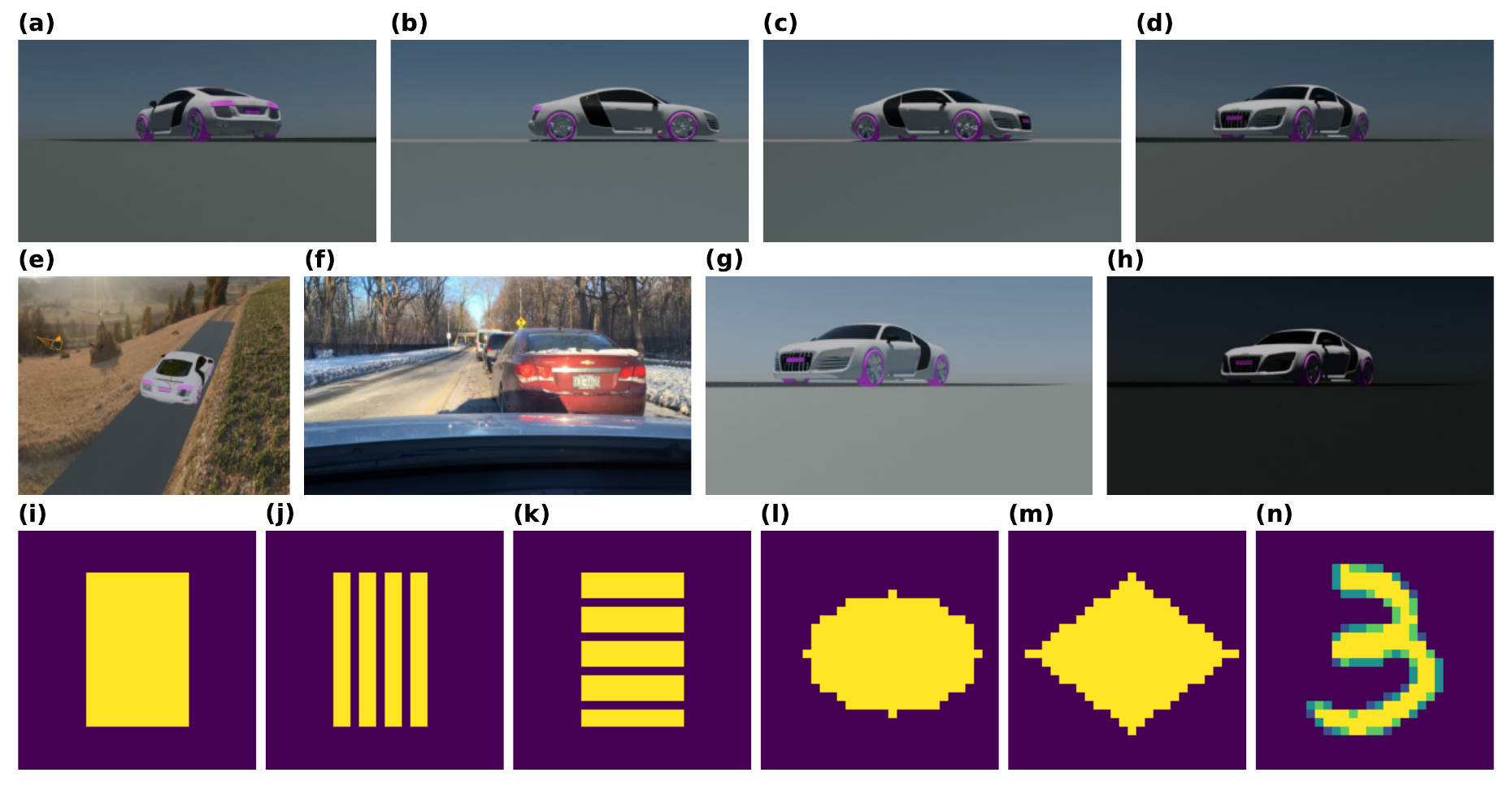}
\caption{Datasets used in this work. \textbf{a--d}, Four representative Blender14k rendering viewpoints ($-30^\circ$, $90^\circ$, $120^\circ$, $-150^\circ$), illustrating the angular coverage of the benchmark. \textbf{e}, An illustrative Blender render with a background, shown for display purposes; the actual benchmark frames use a neutral background. \textbf{f}, A frame from BDD100k, on which YOLOv11n is pre-trained, establishing detection capability across diverse real-world scenes. \textbf{g}, An OOD-Bright frame ($\mathcal{I} \in [1.5, 1.8]$). \textbf{h}, An OOD-LowLight frame ($\mathcal{I} \in [0.05, 0.1]$). \textbf{i--n}, Moving-MNIST stimulus shapes: an axis-aligned rectangle, a rectangle with vertical stripes, a rectangle with horizontal stripes, an ellipse, a diamond, and an irregular digit-like shape.}
\label{fig:dataset}
\end{figure}

Illumination shifts include high light and low light. The two dedicated out-of-distribution (OOD) datasets are constructed by shifting the scene illumination $\mathcal{I}$ beyond the training range while preserving the identical set of viewpoint, depth, and velocity configurations as the ID set. OOD-Bright sets $\mathcal{I} \in [1.5,\,1.8]$ (severe over-exposure, simulating direct headlight glare or low-angle sunlight, Fig.~\ref{fig:dataset}g), and OOD-Lowlight sets $\mathcal{I} \in [0.05,\,0.1]$ (near-darkness, simulating night-time or tunnel conditions, Fig.~\ref{fig:dataset}h). Because geometry and motion are held constant across ID and both OOD splits, any performance gap is attributable solely to the illumination shift, providing a single-variable measurement of illumination sensitivity.

Sensor noise contains four types of pixel-level corruption. Additive Gaussian noise is tested at three severity levels ($\sigma = 0.04$, $0.08$, $0.12$). Multiplicative speckle noise is applied at level $0.15$. Poisson shot noise and salt-and-pepper impulse noise (level $0.05$) simulate photon-counting statistics and sensor defects, respectively. Since the underlying scene geometry and object motion are identical to the clean ID evaluation, any measured degradation isolates the encoder's sensitivity to sensor noise or corruption during transmission. Each corruption is applied to the 8-bit pixel values of both frames in every ID test pair, before detection: Gaussian noise adds $\mathcal{N}(0,(\sigma\cdot255)^{2})$ to each sample; speckle noise multiplies each pixel by $1+0.15\,\eta$ with $\eta\sim\mathcal{N}(0,1)$; shot noise redraws each pixel from a Poisson distribution whose mean is the pixel value itself; and impulse noise reassigns $5\%$ of pixels to $0$ or $255$ with equal probability. A fixed seed is used per frame pair, so every corrupted set is exactly reproducible.

\subsection{Network architecture}
\label{sec:arch}

The regression network maps the motion feature map to two scalar outputs: radial velocity $v_r$ and tangential velocity $v_t$. Its four-channel input comprises the motion feature map, its two spatial gradients and the depth channel.

\begin{figure}[t]
\centering
\includegraphics[width=\textwidth]{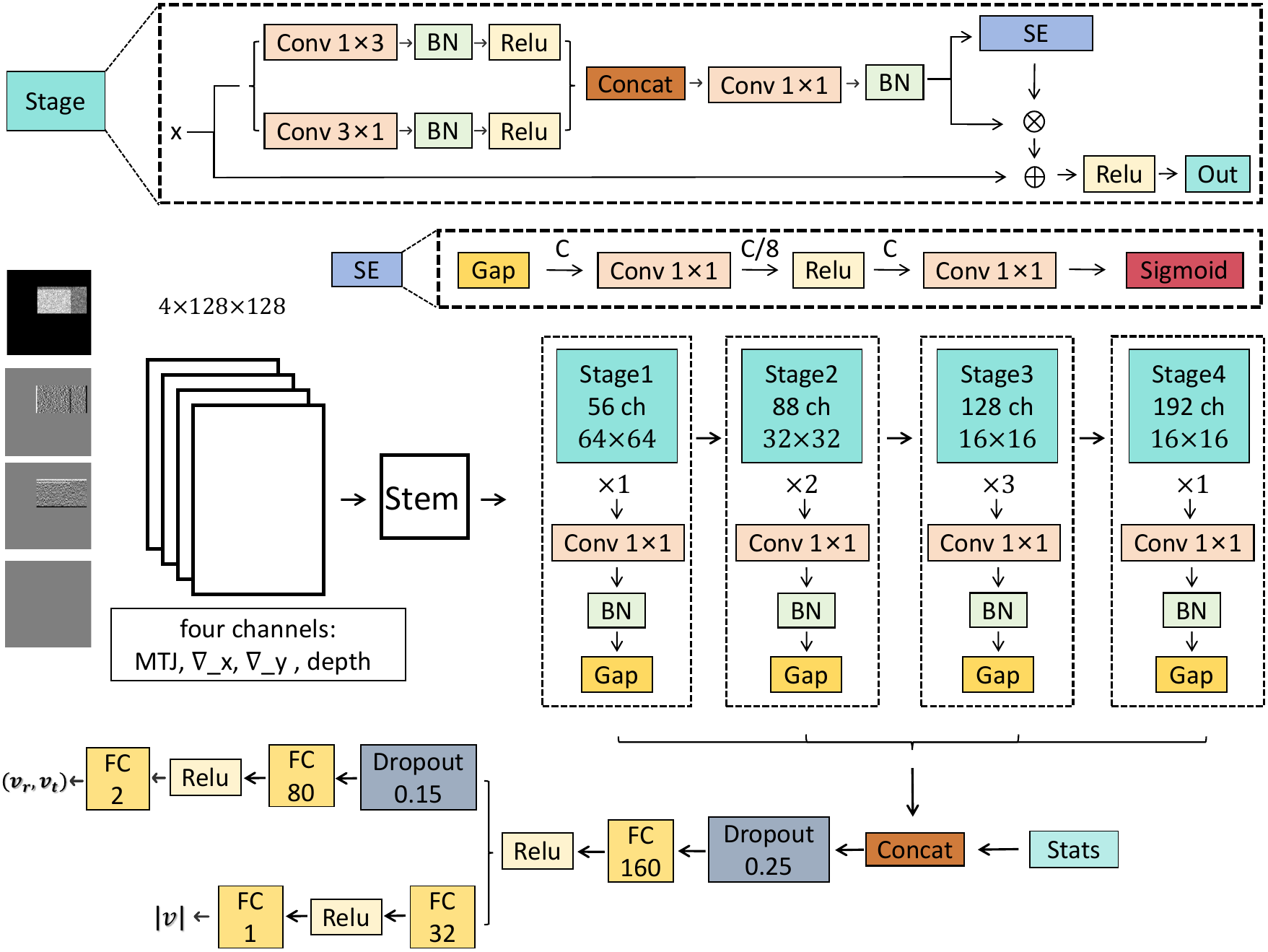}
\caption{Architecture of the Hybrid-m convolutional regression network.
A four-channel input (MTJ, $\nabla_x$ MTJ, $\nabla_y$ MTJ, depth) is processed through a multi-stage residual backbone with asymmetric $1\times3$ and $3\times1$ convolutional branches.
Multi-scale features are fused with parallel-extracted physical statistics before velocity ($v_r$, $v_t$) and auxiliary magnitude outputs.}
\label{fig:architecture}
\end{figure}

Here we report the architecture of the Four-channel Hybrid model (Fig.~\ref{fig:architecture}).
The motion feature map is inherently sparse and its most informative features are concentrated at the boundaries between activated and quiescent regions.
We make this boundary information explicit by augmenting the motion feature map with its $x$- and $y$-direction spatial gradients, computed via central differencing, together with the rendered depth channel, yielding the four-channel representation $[\mathrm{MTJ},\, \nabla_x,\, \nabla_y,\, \mathrm{depth}]$. Omitting depth yields the three-channel variant $[\mathrm{MTJ}, \nabla_x, \nabla_y]$, used to isolate the role of depth (Section~\ref{sec:idoood}) and in the real-video demonstration (Section~\ref{sec:sim2real}).
The depth channel is normalised by z-score using the dataset mean and standard deviation.
Three non-parametric physical statistics---the spatial mean, variance, and active fraction (pixels exceeding $0.5$) of the MTJ probability map---are extracted and fused with the convolutional features before the final regression head, providing a coarse global summary that complements the spatially resolved features.
The backbone is a multi-stage residual network in which each residual block decomposes a standard $3\times3$ convolution into two parallel branches: a $1\times3$ horizontal kernel and a $3\times1$ vertical kernel, whose outputs are concatenated and fused by a $1\times1$ convolution, followed by a squeeze-and-excitation (SE) channel attention module.
This decomposition aligns the kernel geometry with the longitudinal and lateral axes of the bounding-box crop, along which radial and tangential motion respectively manifest.
Channel widths progress through five stages ($32 \to 56 \to 88 \to 128 \to 192$), with block counts $[1, 2, 3, 1]$ per stage.
Multi-scale features from the final four stages are aligned to a common dimension via $1\times1$ convolution, spatially pooled, concatenated, and combined with the physical statistics, then passed to a shared fully-connected layer and finally split into a velocity head (two outputs, $v_r$ and $v_t$) and an auxiliary magnitude head (one output, $\sqrt{v_r^2 + v_t^2}$).

\subsection{Experimental setup}
\label{sec:setup}

\subsubsection{Principle-analysis readout architectures}
\label{sec:readout}

For the classifier in the first stage, we use a compact ResNet-style backbone: a $3\times3$ initial convolution (32 channels) feeds three residual stages of 32, 64, and 128 channels (2 blocks each), followed by global average pooling, dropout, and a 4-way linear head. For the second stage, the proposed pipeline uses a lightweight convolutional regressor---three $3\times3$ convolutional layers (16, 32, 64 channels, each with ReLU and $2\times2$ max-pooling), adaptive average pooling, and a two-layer fully connected head (64$\to$32$\to$1) with dropout---that outputs a scalar displacement. The LSTM baseline uses a 2-layer architecture with a hidden size of 128. Both models are trained under identical hyperparameters: Adam optimiser, learning rate $10^{-3}$, weight decay $10^{-4}$, batch size 32, 150 epochs with early stopping (patience 30). The network architecture and random seed are held constant across all shape variants, so any performance difference is attributable to the shape property of the input rather than to model capacity or optimisation stochasticity.

\subsubsection{Data preprocessing and split}
\label{sec:split}

All frames are processed according to the pipeline described at the beginning of Section~\ref{sec:method}.
YOLOv11n detects vehicles and produces per-vehicle bounding-box crops from both frames.
Each crop pair is binarized, with the interior mapped to high input ($0.835$\,V for MTJ) and the exterior to low input ($0$\,V for MTJ), and passed through the short-term-memory encoder to generate the motion-sensitive feature map.
The ID set is partitioned into training ($80\%$) and validation ($20\%$) at the sample level, with stratification over viewpoint--depth combinations so that frames from the same spatial configuration cannot appear in both partitions. The validation split is held out from the weight updates: it serves only for early stopping and checkpoint selection.
Both illumination-shifted OOD datasets are held out entirely and used only for final evaluation. For sensor-noise evaluation, perturbations are applied to the ID test split at inference time; no noise-augmented data is used during training.

\subsubsection{Training protocol}
\label{sec:train}

All variants are trained under identical conditions.
The loss function is a composite of Smooth-L1 losses: the velocity loss is weighted by a factor of $2.0$ on the radial component to prioritise longitudinal precision, and an auxiliary magnitude loss (weight $0.3$) provides additional regularization through a physically meaningful derived quantity.
We use the AdamW optimizer with an initial learning rate of $10^{-3}$ and weight decay of $10^{-4}$.
The learning rate follows a linear warmup over $5$ epochs followed by a cosine decay to $10^{-3}$ of the initial value.
Training is capped at $200$ epochs with a batch size of $64$, using early stopping triggered after $50$ epochs without improvement on validation loss.
Input data is augmented during training by adding Gaussian noise ($\sigma = 0.015$, applied with probability $0.5$) to the MTJ channel only.
All reported MAE values are computed on the held-out validation set at the checkpoint of lowest validation loss.

\subsubsection{Continuous-input framing for video streams}
\label{sec:continuous}

Real driving perception is carried out in a continuous video stream rather than isolated frame pairs. The Blender14k benchmark generates 14{,}000 independent frame pairs with an inter-frame interval of 50\,ms, matching a 20\,fps capture rate (Section~\ref{sec:blender}). In deployment, the same frequency is applied to the stream: frames are sampled every 50\,ms, and consecutive frames $(F_k, F_{k+1})$ are grouped into pairs, so that the $k$-th pair consists of frames $k$ and $k+1$. Consecutive pairs therefore share one frame ($(F_1, F_2), (F_2, F_3), (F_3, F_4), \dots$), i.e., a sliding window of length two with stride one. The reuse of one frame in two pairs is consistent with the device physics: the short-term-memory encoder is reset to the P state at the start of each pair (Section~\ref{sec:mtjimpl}). No additional buffering is required beyond one frame of memory. Because the end-to-end latency of the pipeline (28.75\,ms, Table~S6 of the supplementary material) is shorter than the 50\,ms frame period, velocity estimates are produced at the full 20\,fps rate with a one-frame look-ahead delay, satisfying real-time constraints. A qualitative end-to-end demonstration of this framing on real driving footage is reported in Section~\ref{sec:sim2real}.

\subsubsection{Optical-flow baseline}
\label{sec:baseline}

We use RAFT~\cite{Teed2020} as the optical-flow baseline. RAFT is a separate network: it takes the frame pair and predicts dense optical flow, and its own regression head estimates the radial and tangential velocity from that flow. It does not use the YOLO detector or the short-term-memory encoder. The baseline is evaluated on the same data splits and the same hardware as our pipeline, with a regression head of comparable capacity (${\sim}590$\,K parameters).

\subsection{Evaluation metrics}
\label{sec:metrics}

Velocity estimation accuracy is quantified by the mean absolute error (MAE) of the radial ($v_r$) and tangential ($v_t$) velocity components, evaluated separately on the held-out validation set at the checkpoint of lowest validation loss:
\begin{equation}
\mathrm{MAE}_v = \frac{1}{N}\sum_{i=1}^{N} \left| v^{(i)} - \hat{v}^{(i)} \right|,
\label{eq:mae}
\end{equation}
where $v^{(i)}$ and $\hat{v}^{(i)}$ denote the ground-truth and predicted velocity of sample $i$, respectively.
On the Moving-MNIST displacement task, the same MAE is computed over the normalised displacement in $[-5, +5]$ pixels.
Direction classification on the principle-analysis benchmark is reported as four-way accuracy---the fraction of test samples assigned to the correct one of the four motion directions (left, right, up, down) (random guessing gives 25\%). Because the position of the overlap can reveal the motion axis (horizontal vs.\ vertical) even when it carries no directional information, a four-way classifier can score well above 25\% from axis knowledge alone. We therefore also report the binary left/right and up/down accuracies (random guess $= 50\%$): on the position-symmetric control dataset, opposite directions produce pixel-identical overlap maps, so these binary tasks can only be solved from genuinely direction-sensitive encoding and are the unbiased measures of directional information.
In addition to MAE, we use a threshold accuracy metric Acc@$x$: an estimate is considered accurate when its error lies within $[-x, x]$, with $x = 1$, $2$, $3$\,m\,s$^{-1}$. MAE reflects the average error; Acc@$x$ reflects the fraction of estimates within a given tolerance. We additionally report the sign-direction accuracy: the fraction of samples for which the sign of the predicted velocity matches the ground truth, evaluated separately for the radial component (approaching vs.\ receding) and the tangential component (left vs.\ right). Acc@$x$ and sign-direction accuracy are reported on the in-domain benchmark; the out-of-domain evaluation reports MAE and its degradation relative to the ID baseline, which directly quantifies robustness to perturbation.

\subsection{Energy consumption and latency estimation}
\label{sec:energyest}

All neural-network components---YOLO, the convolutional regressor, and RAFT---were measured on the same NVIDIA GPU under identical conditions.
Energy was quantified by polling GPU power draw via \texttt{nvidia-smi} over a $10$\,s continuous inference window and subtracting the idle baseline.
The full-pipeline GPU measurement of the proposed pipeline includes a $64$-cycle Monte-Carlo simulation of the short-term-memory encoder executed on GPU; this simulation is an artificial software cost with no counterpart in a hardware implementation.

\section{Results}
\label{sec:results}

\subsection{Moving MNIST: directional encoding and structural ablations}
\label{sec:mmresults}

Before evaluating velocity regression, we first test whether the encoder captures motion direction, the minimum information required for velocity estimation. The simplified Moving-MNIST-style tasks allow us to test directional encoding before introducing vehicle detection or the full regression network. On the first-stage four-direction Moving-MNIST-style dataset (Section~\ref{sec:movingmnist}), the ResNet readout described in Section~\ref{sec:readout} achieves 99.75\% classification accuracy, demonstrating that the motion feature map contains sufficient information to distinguish the four directions.

However, high classification accuracy alone does not prove that direction is encoded by temporal asymmetry. This distinction is essential to our claim: if the directional information came from the spatial position of the overlap rather than from the ordered frame history, a simple software overlap computation would suffice and the short-term-memory mechanism would offer no advantage. Because the overlap region---the pixels activated in both frames, as defined in Section~\ref{sec:motionenc}---may shift with the direction of motion, the classifier could instead exploit its spatial position. We therefore use the position-symmetric control dataset (construction details in Section~\ref{sec:movingmnist}) to remove this positional cue and to distinguish spatial overlap information from genuinely direction-sensitive temporal encoding. For opposite directions with the same displacement, the overlap maps are pixel-identical---that is, identical in pixel value at every location. Consequently, the spatial overlap representation alone cannot distinguish left from right or up from down once the positional cue has been removed. The AND baseline computes the pixel-wise logical conjunction $A_t \land A_{t+1}$ of the two aligned binary frames and therefore serves as a temporal-order-free spatial-overlap baseline. It contains no memory of which frame came first and is unchanged when the two frames are exchanged; once spatial position is controlled, it cannot distinguish opposite directions. Figure 4a shows the two input frames of a horizontal-left pair together with the software-overlap feature and the short-term-memory feature. The software-overlap map is symmetric and binary, whereas the short-term-memory map is graded and asymmetric along the motion axis, thereby retaining directional information through the ordered frame history. The software-overlap map is a spatially symmetric binary pattern containing only active and inactive pixels, with no direction-dependent gradient. It therefore indicates where the two frames overlap but not which direction the object moves.
Table~\ref{tab:symmetry} reports the resulting classification accuracy; for reference, random guessing yields 50\% on the balanced binary direction tasks and 25\% on the balanced four-way task. The 50\% four-way accuracy of the software-overlap baseline therefore does not indicate directional information; it arises from the horizontal or vertical axis of the overlap position. The short-term-memory encoder, by contrast, reaches 100.0\% on all three metrics---including on (size, line) combinations never seen during training---demonstrating that the directional information is an intrinsic property of the thermal encoding, independent of canvas position and shape size. The training curves in Fig. S2 show that the software-overlap classifier remains at random-guess level for the binary direction tasks, whereas the short-term-memory classifier converges to near-perfect accuracy. Both classifiers use the same architecture and training protocol and differ only in their input representation: the classifier using short-term-memory encoding converges to perfect accuracy, whereas the classifier using software overlap remains at random-guess level.

\begin{table}[htbp]
\centering
\caption{Four-way direction classification on the position-symmetric control dataset. Validation uses (size, line) combinations never seen in training. Four-way accuracy denotes classification into all four motion directions (random guess $= 25\%$); left/right and up/down accuracies denote the two binary direction tasks (random guess $= 50\%$). Four-way accuracy is partly driven by the axis (horizontal vs.\ vertical) of the overlap position, so the binary left/right and up/down accuracies are reported as the unbiased measures of directional information.}
\label{tab:symmetry}
\begin{tabular}{lccc}
\hline
Feature encoder & 4-way acc.\ & left/right & up/down \\
\hline
AND (software overlap)   & 50.0\% & 50.0\% & 50.0\% \\
MTJ (thermal encoding)   & \textbf{100.0\%} & \textbf{100.0\%} & \textbf{100.0\%} \\
\hline
\end{tabular}
\end{table}

\begin{figure}[htbp]
\centering
\includegraphics[width=\textwidth]{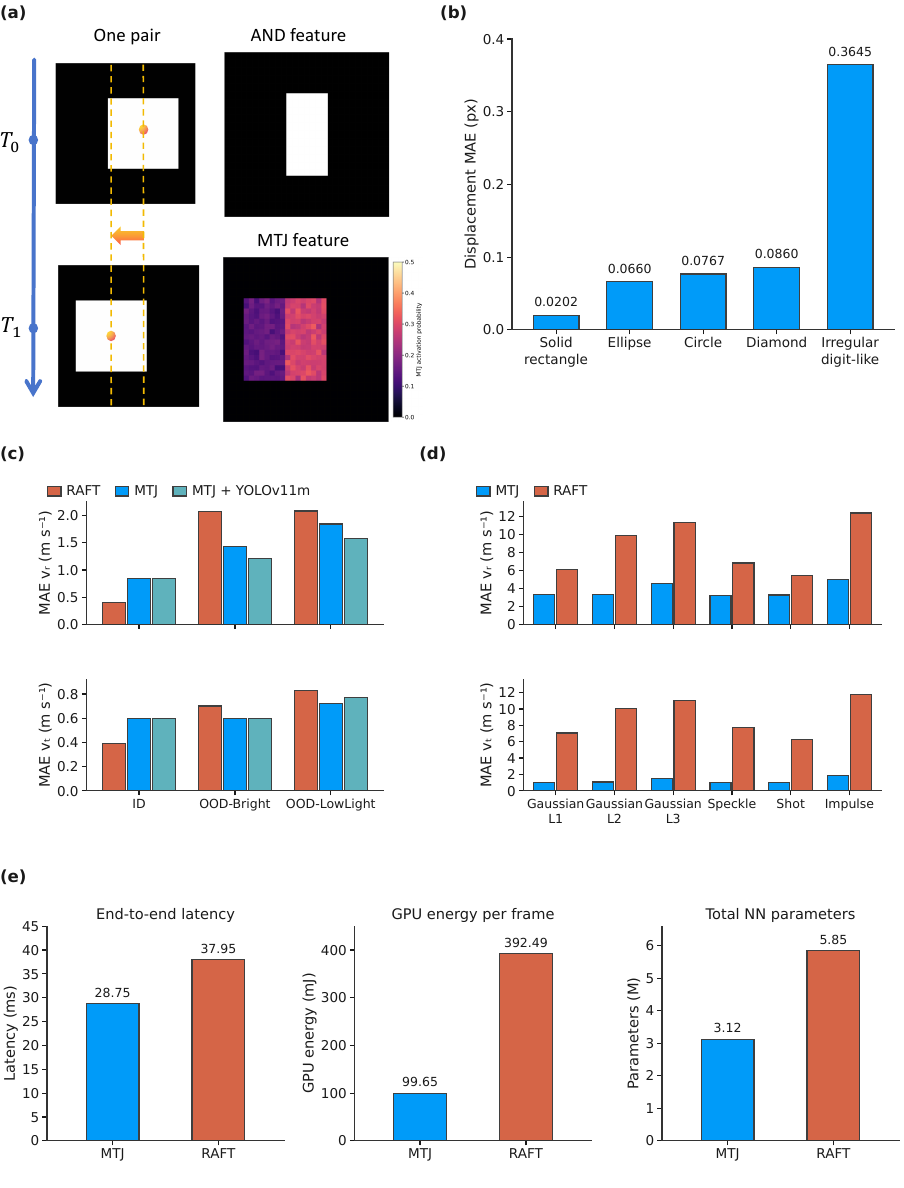}
\caption{Principle and robustness of the short-term-memory motion encoder (parameters extracted from MTJ characterisation). \textbf{a}, Feature encoding of a horizontal-left pair on the position-symmetric dataset: the two input frames ($T_0$, $T_1$) with their object-centre lines and the displacement arrow, alongside the AND (overlap) feature and the short-term-memory feature. The AND map is a symmetric binary blob, while the short-term-memory map is graded and asymmetric along the motion axis. \textbf{b}, Displacement-regression MAE of the encoder across the five shape variants (solid rectangle, ellipse, circle, diamond, irregular digit-like). \textbf{c}, Velocity-regression MAE under in-domain, OOD-Bright and OOD-LowLight illumination for the proposed pipeline, its variant with the larger YOLOv11m detector, and the RAFT baseline. \textbf{d}, Velocity-regression MAE under six sensor-noise conditions (Gaussian at three severity levels, speckle, shot, impulse); upper panel, radial MAE; lower panel, tangential MAE. \textbf{e}, End-to-end latency, GPU energy per frame, and total parameter count of the proposed and RAFT pipelines.}
\label{fig:principle}
\end{figure}

The encoder with short-term memory thus encodes directional information efficiently. However, this pixel-wise memory mechanism could be prone to degradation when the target has a complex contour or internal texture. For this reason, we next ask whether the geometry and internal structure of the input affect how accurately motion can be decoded. The question is directly relevant to the full pipeline, because YOLO supplies solid, axis-aligned rectangular inputs; the shape ablation tests whether this simplification is compatible with accurate displacement regression. In the second stage, we evaluate displacement regression on the  Moving-MNIST-style dataset described in Section~\ref{sec:movingmnist}, using the readout architectures and training protocol in Section~\ref{sec:readout}. Five shape variants are compared under identical conditions, with the detailed results provided in Table S1. As is shown in Figure~4b, the solid rectangle achieves the lowest displacement MAE (0.0202, compared with 0.0273 for the LSTM baseline), whereas the other shape variants fall in the 0.06--0.36 MAE range, with the irregular digit-like shape performing worst. These results show that input geometry and internal structure strongly affect displacement estimation. The shape ablation therefore tests motion decoding under controlled conditions before the encoder is applied to vehicle velocity estimation. It can be seen that input structure has such a strong effect on the performance. The reason is that it changes the activation pattern of the encoder, and with it both the information available to the readout and the energy consumption, which scales with the number of activated sites in the physical array. To examine this, we measure the sparsity of the motion feature map, defined here as the fraction of inactive sites. Sparsity is therefore a trade-off between energy efficiency and information, not a quantity to be maximised: the irregular digit-like shape has the highest sparsity (92.21\%) yet the worst regression performance, because its fragmented overlap preserves less informative motion structure. For the rectangle, ellipse, circle and diamond, the overlap remains solid and connected, and the activation map stays in a narrow 71.9\%--74.9\% band. The benefit therefore arises from the quality and connectivity of the sparse activation rather than from the sparsity ratio itself.

To separate the effect of contour geometry from that of internal structural complexity, we perform an internal-stripe ablation using the same second-stage displacement task and training protocol described in Sections 2.3.1 and 2.5.1. The stripe construction and detailed results are provided in Table S2. In this control, the outer rectangle is held fixed while the number of internal stripes is varied, allowing us to isolate the effect of internal structural complexity from changes in the outer contour. Increasing internal stripe complexity disrupts the connectivity of the overlap region and increases displacement MAE from 0.0202 for the solid rectangle to the 0.05--0.07 range across the stripe variants; the detailed results are listed in Table S2. Taken together, the two ablations show that the shape and texture complexity of the input degrades velocity estimation, so objects must be simplified before they reach the encoder. This is exactly what the YOLO bounding-box stage supplies, since real detectors output axis-aligned rectangles and rectangularisation places the encoder in its optimal input regime (solid, connected, axis-aligned overlap).

\subsection{In-domain and out-of-domain evaluation}
\label{sec:idoood}

\subsubsection{In-domain velocity regression}
\label{sec:idreg}

Having identified the motion encoding mechanism, we next evaluate the performance of complete pipeline for velocity inference task on Blender14k. We first measure nominal-condition performance on the in-domain (ID) validation set to validate the pipeline performance under normal illumination condition and then evaluate out-of-domain (OOD) sets in which geometry and motion are preserved while illumination condition is changed. Table~\ref{tab:acc} reports Acc@$x$ and sign-direction accuracy on the held-out validation split of the Blender14k ID benchmark (dataset construction in Section~\ref{sec:blender}; partitioning in Section~\ref{sec:split}), as defined in Section~\ref{sec:metrics}: Acc@$x$ is the fraction of estimates within $x\,\mathrm{m\,s^{-1}}$ of the ground truth, while sign-direction accuracy measures whether the predicted direction of motion has the correct sign. The split contains 2{,}800 samples, corresponding to 20\% of the ID set, and is not used for weight updates. Table~\ref{tab:id_regression} reports the corresponding MAE results, including the depth-ablation comparison.
Under nominal illumination, both pipelines show good performance in sign accuracy, and our proposed pipeline shows comparable velocity accuracy as the tolerance is relaxed. To determine whether short-term memory is necessary for velocity regression rather than merely an implementation detail, we perform a three-way ablation of the encoding pipeline (Section S6, Table S3). Removing short-term memory increases the radial MAE by approximately a factor of 11, showing that short-term memory is necessary for accurate velocity regression.

Furthermore, we construct two variants of the regression network to test whether the remaining regression error is partly limited by model capacity: Hybrid-n, the narrower baseline configuration, and Hybrid-m, a widened version with increased channel widths and additional residual blocks. The two variants share the same overall architecture and differ only in capacity (Section~\ref{sec:arch}), allowing the effect of model size to be examined without changing the architecture. In development runs, increasing capacity from Hybrid-n to Hybrid-m reduces radial MAE from 1.018 to 0.891 m\,s$^{-1}$ and tangential MAE from 0.730 to 0.612 m\,s$^{-1}$. These improvements indicate that part of the residual error is capacity-limited; we therefore use Hybrid-m for subsequent comparisons.

\begin{table}[h]
\centering
\caption{Threshold accuracy Acc@$x$ and sign-direction accuracy on the ID validation set (2{,}800 samples).}
\label{tab:acc}
\begin{tabular}{lcccc}
\hline
 & \multicolumn{2}{c}{MTJ} & \multicolumn{2}{c}{RAFT} \\
\cline{2-5}
Metric & $v_r$ & $v_t$ & $v_r$ & $v_t$ \\
\hline
Acc@1 & 79.9\% & 81.8\% & 92.1\% & 95.5\% \\
Acc@2 & 94.3\% & 98.9\% & 99.2\% & 99.9\% \\
Acc@3 & 96.4\% & 99.8\% & 99.8\% & 100.0\% \\
Sign accuracy & 84.75\% & 100.0\% & 85.46\% & 100.0\% \\
\hline
\end{tabular}
\end{table}

\begin{table}[h]
\centering
\caption{In-domain velocity regression results. MAE values in m\,s$^{-1}$. The RAFT baseline is a separate optical-flow network, evaluated on the same data and hardware.}
\label{tab:id_regression}
\begin{tabular}{lccc}
\hline
Model & Params & MAE$_r$ & MAE$_t$ \\
\hline
Hybrid-m (four-channel, with depth)     & $\sim$500K & \textbf{0.84} & \textbf{0.60} \\[2pt]
Hybrid-m (three-channel, no depth)      & $\sim$536K & 0.967 & 0.607 \\[2pt]
\hline
RAFT + regressor            & 590K (regressor only) & 0.41 & 0.39 \\
\hline
\end{tabular}
\end{table}

To determine whether depth supplies the motion signal itself or merely provides an auxiliary scale cue, we compare the four-channel model with a three-channel variant in which depth is removed while the motion feature map and its spatial gradients are retained. This comparison also establishes whether the pipeline can operate in settings where depth is unavailable. Removing depth increases radial MAE from 0.84 to 0.967 m\,s$^{-1}$ while leaving tangential MAE essentially unchanged (0.60 versus 0.607 m\,s$^{-1}$). Depth therefore primarily improves radial scale estimation rather than serving as the main source of motion information. The training and validation loss curves are provided in Fig. S3. They show that adding depth stabilises convergence, consistent with the improvement in radial accuracy reported in Table~\ref{tab:id_regression}.

\subsubsection{Illumination shifts}
\label{sec:illum}

Although RAFT shows good performance under nominal illumination, its reliance on brightness constancy makes it vulnerable when illumination changes. Meanwhile our proposed pipeline possesses a mechanism that is less susceptible to illumination conditions. We therefore evaluate whether the proposed pipeline maintains its performance on the OOD-Bright and OOD-Lowlight sets described in Section~\ref{sec:perturb}, where geometry and motion are held fixed and illumination is the primary changing factor.

Figure~4c reports velocity-regression MAE under extreme illumination shifts for the proposed pipeline, its variant with the larger YOLOv11m detector, and the RAFT baseline. Relative to the in-domain condition, RAFT's errors increase by over 400\% in $v_r$ and by 79--113\% in $v_t$ under both OOD conditions, whereas the proposed pipeline limits the $v_r$ increase to 70--119\% and the $v_t$ increase to 0--20\%, with no tangential degradation under OOD-Bright. This indicates that our proposed pipeline shows better robustness under extreme shifts in illumination condition. Replacing the default detector with the larger YOLOv11m reduces the OOD-induced radial MAE increase by only 0.22--0.27\,m\,s$^{-1}$, so the remaining error is unlikely to be explained by localisation alone; the tangential estimates are essentially unaffected by the detector change. (The two detector variants share the same ID baseline; their localisation agreement is quantified in Section~S5.) The complete data are listed in Table~S4 of the supplementary material.

\subsubsection{Sensor noise}
\label{sec:noise}

We next test whether the robustness observed under illumination shifts extends to pixel-level sensor noise. Figure~4d reports performance under additive Gaussian noise, multiplicative speckle noise, Poisson shot noise and salt-and-pepper impulse noise applied to the ID evaluation split as described in Section~\ref{sec:perturb}.
Two patterns stand out in Figure~4d. First, in both tangential and radial velocity regression the proposed pipeline shows better robustness against all types of sensor noise over RAFT, and meanwhile the tangential advantage over RAFT is consistently larger than the radial one: in the lower panel ($v_t$), the proposed pipeline's tangential MAE remains around 1\,m\,s$^{-1}$ across all four noise types, whereas RAFT's tangential error is consistently several times higher.
Second, the proposed pipeline also degrades more gradually as perturbation strength increases. The two panels of Figure~4d share the noise-condition axis---Gaussian L1, L2 and L3, followed by speckle, shot and impulse noise---with radial MAE shown in the upper panel and tangential MAE in the lower panel, and the Gaussian levels L1, L2 and L3 correspond to $\sigma = 0.04$, $0.08$ and $0.12$, respectively. In the upper panel, the proposed pipeline's radial MAE rises only from 3.31\,m\,s$^{-1}$ at L1 to 4.52\,m\,s$^{-1}$ at L3, whereas RAFT's rises from 6.14 to 11.27\,m\,s$^{-1}$; in the lower panel, the proposed pipeline's tangential MAE stays around 1\,m\,s$^{-1}$ across the Gaussian levels. Impulse noise produces the largest degradation for both pipelines, yet the proposed pipeline's radial MAE of 4.96\,m\,s$^{-1}$ (upper panel) remains less than half of RAFT's 12.35\,m\,s$^{-1}$.
The full numbers are listed in Table~S5 of the supplementary material, which also reports the RAFT-to-proposed-pipeline MAE ratio for every condition; all ratios exceed one, confirming that the proposed pipeline achieves lower MAE than RAFT across every tested sensor-noise condition.
Two conclusions follow from these patterns. First, the robustness advantage is particularly pronounced for tangential velocity. Second, the widening gap under increasing Gaussian noise shows that the proposed pipeline degrades more gradually with perturbation strength. Together, these results demonstrate that its robustness extends beyond illumination shifts to multiple forms of sensor noise.

\subsection{Energy consumption and latency}
\label{sec:efficiency}

Beyond accuracy and robustness, edge deployment also requires low per-inference cost. We therefore compare the end-to-end latency, energy consumption and parameter count of the two pipelines. The direct correspondence between short-term memory and MTJ dynamics yields sparse motion features without dense optical-flow computation; together with the lightweight regressor, this contributes to the observed reductions in energy and latency. The GPU energy and latency values are measured directly, whereas the MTJ array energy is estimated separately from the measured per-neuron consumption and should not be conflated with the GPU measurement. The full numbers are listed in Table~S6 of the supplementary material.

Two conclusions follow.
First, against the RAFT baseline---$392.49$\,mJ and $37.95$\,ms on the same GPU---the proposed pipeline achieves a $75\%$ reduction in GPU energy and a $24\%$ reduction in latency.
This advantage stems from the compact regressor, which requires only $0.54$\,M parameters and $7.42$\,mJ per inference, compared with RAFT's $36.25$\,ms and its dominant energy share in the $5.85$\,M pipeline; the short-term-memory encoder itself is a physical device and introduces no neural-network parameters.

When the Monte-Carlo simulation of the MTJ layer (Section~\ref{sec:energyest}) is removed, the remaining GPU workload consists solely of YOLO detection ($92.23$\,mJ, $24.09$\,ms) and the convolutional regressor ($7.42$\,mJ, $4.66$\,ms), yielding an end-to-end GPU energy of $99.65$\,mJ and a latency of $28.75$\,ms. The MTJ device array itself operates at a fundamentally different energy scale. With only $5.79\%$ of the $16{,}384$ differential neurons activating per frame, the total MTJ device energy---computed from the measured per-neuron consumption of ${\sim}0.6$\,nJ under the same pulse protocol~\cite{liu2025human}---amounts to approximately $0.53\,\mu$J per frame, five orders of magnitude below the GPU energy of $99.65$\,mJ and entirely negligible at the system level ($0.0005\%$ of the GPU energy). The latency of the physical MTJ array is governed by the nanosecond-scale switching time of individual junctions and the parallel readout of all sites, adding no measurable contribution to the end-to-end pipeline latency.
Second, the $94.21\%$ sparsity of the short-term-memory encoder emerges as a direct physical consequence of the thermal-accumulation mechanism and is preserved under various perturbations.

\subsection{Simulation-to-reality demonstration}
\label{sec:sim2real}

\label{sec:real-demo}

For the qualitative real-video demonstration, we use a single driving clip (30 fps, $1920\times1080$, 1.9 s, 57 frames). Frames are sampled at 20 fps using the continuous-input protocol described in Section~\ref{sec:continuous}, and the largest car target is detected and tracked using class filtering and IoU-based continuity. Each consecutive frame pair is processed by the motion-encoding layer and the no-depth three-channel regressor $[feature,\nabla_x,\nabla_y]$ described in Section~\ref{sec:arch}. The complete demonstration therefore evaluates detection, motion encoding and velocity regression without requiring a depth input. The detector front-end is trained on BDD100k and therefore operates well on real frames; the motion encoder and regressor are trained on synthetic Blender14k data, so the demonstration is qualitative: it establishes that the full pipeline---detection, thermal encoding, and regression---runs correctly on real footage, and that the estimated velocities vary consistently with the vehicle's observed motion. Because only one clip is evaluated, this experiment is presented solely as a qualitative end-to-end demonstration rather than evidence of quantitative real-world generalisation.

\begin{figure}[htbp]
\centering
\includegraphics[width=\textwidth]{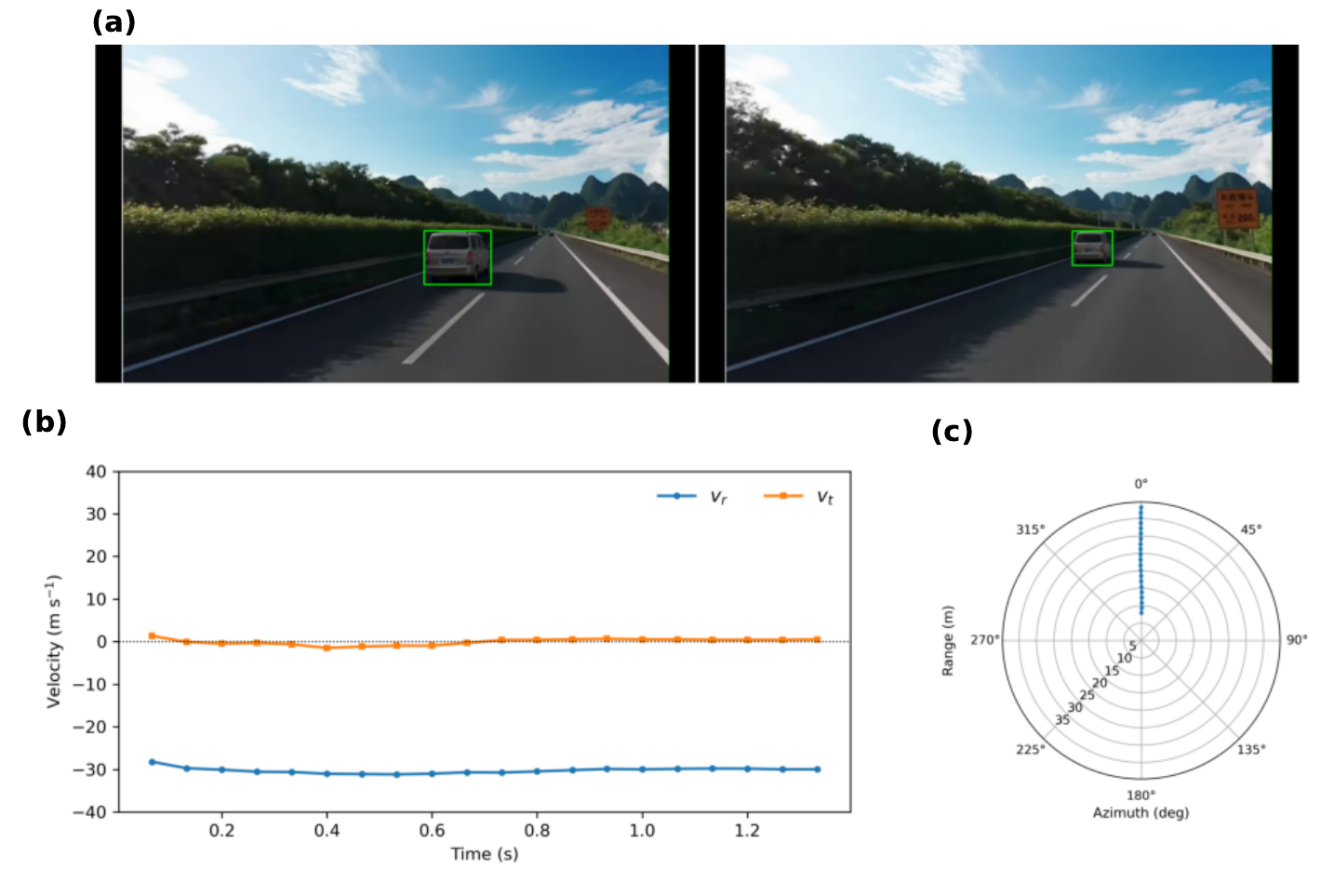}
\caption{Simulation-to-reality demonstration on real driving footage. \textbf{(a)} Two annotated frames from the reliable receding segment, showing the tracked car bounding box. \textbf{(b)} Velocity estimates over the reliable receding segment after a linear coordinate transform that compensates for the offset between the image centre and the vanishing point of the vehicle's path---the radial estimate stays around $-30$ m\,s$^{-1}$ and the tangential estimate is effectively zero. \textbf{(c)} Trajectory reconstructed in polar coordinates from the transformed estimates, with the radius growing from 8 to ${\sim}38$\,m along a straight bearing.}
\label{fig:sim2real}
\end{figure}

Figure~\ref{fig:sim2real}a shows two annotated frames from the segment in which the tracked vehicle recedes from the camera. Figure~\ref{fig:sim2real}b plots the velocity estimates over this reliable segment after a linear coordinate transform that compensates for the offset between the image centre and the vanishing point of the vehicle's path. The radial estimate is consistently negative (around $-30$\,m\,s$^{-1}$) and the tangential estimate is effectively zero, consistent with the vehicle receding along a straight path. Figure~\ref{fig:sim2real}c reconstructs the resulting trajectory in polar coordinates from the transformed estimates ($r \leftarrow r - v_r\,\Delta t$, $\theta \leftarrow \theta + (v_t/r)\,\Delta t$, $\Delta t = 50$\,ms). With the tangential component suppressed, the radius grows from 8 to ${\sim}38$\,m along a straight bearing---the physically expected path of a vehicle receding on a straight road.

\section{Discussion}
\label{sec:discussion}

We propose a perception pipeline that combines YOLO-based localisation and input simplification, short-term-memory motion encoding, and lightweight velocity regression. MTJs provide an efficient physical implementation of the memory-based encoder. Our results establish four main properties of this pipeline: temporal asymmetry supplies directional information, solid rectangular inputs support accurate displacement regression, the representation remains robust under illumination shifts and sensor noise, and sparse encoding together with a compact readout reduces computational cost. On the position-symmetric control dataset, we compared the motion encoding against the AND (overlap) operation and found that the key difference lies not in the overlap itself but in the directional information that only the neuron with short-term memory provides. We further showed that axis-aligned rectangles are the ideal input for the encoder: real-world objects, whose disconnectedness and irregular geometry degrade the encoding when fed directly, are best represented through the rectangular crops supplied by a YOLO detection head at the front of the pipeline.

Compared with conventional motion-perception approaches, the proposed pipeline avoids dense optical-flow computation. It first localises vehicles and simplifies their input structure, then encodes inter-frame motion within the cropped regions and estimates velocity with a lightweight regressor. In our physical implementation, the short-term memory required by the encoder is provided by MTJ thermal dynamics, which produce sparse activation without software gating and contribute to the system's low energy consumption.

The separation of functions in this design also changes how the pipeline is trained. Each stage of the pipeline---YOLO detection, MTJ motion encoding, and velocity regression---can be trained on different datasets according to specific needs, and their combination still produces the desired outcome. The detector is trained on real imagery, the encoder on simple synthetic stimuli that is generated from the Blender14k frames. This modular structure avoids the requirement of collecting one large, carefully labelled dataset covering every condition the system will face, which is costly to build for driving scenes. It also makes improvement and maintenance of this pipeline easier. When a failure is traced to one stage, only that stage needs retraining or fine-tuning, rather than the whole model, reducing training cost and time and saving computation. Because the errors of the stages are separable, the contribution of each component can also be analysed independently, as we do throughout Sections~3.1 and~3.2, offering substantial potential for customization.

The two layers also divide the responsibility for robustness. We argue that the robustness of the pipeline---across illumination shifts and various types of sensor noise---comes from both the YOLO and the MTJ layer, rather than from either alone. Though the accuracy of the YOLO box would decrease when the model is tested on noise types it has never seen during training, this instability lies in a controlled realm, especially under increased Gaussian noise from $\sigma=0.04$ to $0.08$: the pipeline MAE remains almost unchanged, fluctuating slightly around 3.3 m/s ($v_r$) and 1 m/s ($v_t$), whereas RAFT's MAE nearly doubles under the same perturbation. This bounded degradation is further supported under illumination shifts, where replacing YOLOv11n with the larger YOLOv11m reduces OOD $v_r$ MAE by only $0.22$--$0.27$ m/s. As described in Section~\ref{sec:energyest}, the MTJ layer undergoes a 64-cycle Monte-Carlo process that averages out the stochastic switching noise and produces a reliable feature map for the downstream network. Since the MTJ array operates within a negligible time compared with the total pipeline latency, this averaging adds no extra load. Yet the encoder is not merely a convenient add-on: without its short-term memory, the pipeline collapses ($11\times$, Section~S6 of the supplementary material).

Robustness makes the pipeline usable under difficult conditions; its cost determines how widely it can be used. The value of this pipeline in real-life driving applications is remarkable. First is its low end-to-end latency and energy consumption, which bridges the gap between method validation and industrial deployment. Conventionally, high-accuracy optical-flow methods such as RAFT carry a prohibitive energy cost that prevents their mass deployment on edge-computing devices. The pipeline operates at lower parameter count (3.12M vs.\ 5.85M), latency (28.75 vs.\ 37.95 ms) and energy (-75\%) than the optical-flow baseline, without requiring specialised sensing hardware. The qualitative transfer from synthetic data (Blender14k) to a real driving scene further reveals the flexibility of the design. More broadly, the functional properties of nanodevices---stochasticity, thermal sensitivity, nanosecond relaxation---are not imperfections to be engineered away, but computational resources to be harnessed.

From the camera's viewpoint, the estimated velocity is reliable; however, the geometry of the scene must also be taken into account. Often in practice, the image centre and the vanishing point of the path do not coincide, and a vehicle moving straight away appears to drift sideways. We have applied a linear coordinate transform that compensates for this offset to recover the true radial and tangential motion, as done in the real-video demonstration (Section~\ref{sec:sim2real}). It's also discovered that the estimates remain reliable only while the vehicle lies within the depth range on which the regressor was trained, and targets too close to the camera or too far away fall outside the working range.

\section{Conclusion}
\label{sec:conclusion}

We designed a perception pipeline in which neurons with short-term memory serve as the motion-sensing element, with YOLO detection and a lightweight regressor completing the system. Its core is the short-term memory of the device and the temporal asymmetry of the encoding. Validation on the Moving-MNIST series has established that the feature map carries directional information (99.75\% four-way accuracy); that the information comes from the thermal encoding rather than the spatial position of the overlap (100.0\% against 50.0\% random guess on the position-symmetric control dataset); and that the encoder works best on the axis-aligned rectangles a YOLO detector supplies (MAE 0.0202, versus 0.0273 for the LSTM).

The same mechanism carries into the full pipeline: on the Blender14k validation set, removing the short-term memory degrades the radial MAE by a factor of 11. The design also provides a dual robustness guarantee, from the YOLO and the MTJ layers. Under illumination shift the radial MAE degradation stays within 70--119\% where RAFT degrades by over 400\%, and the tangential estimate remains nearly immune; across four sensor-noise types the pipeline outperforms RAFT by at least 1.66$\times$ in $v_r$ and 5.9$\times$ in $v_t$. Efficiency comes with it: a 75\% reduction in GPU energy and a 47\% reduction in parameters, with 94.21\% of the MTJ sites quiescent and an estimated 0.53\,$\mu$J per frame. Because each stage is trained independently on its own dataset, the pipeline also needs no end-to-end training on a single large corpus. On real driving footage the full pipeline runs end-to-end and returns reasonable velocity estimates for a receding vehicle. This work replaces the brightness-constancy assumption at the physical level rather than mitigating it in software, and extends neuromorphic computing to motion perception.

\funding{This work is supported by the Guangdong Science and Technology Department (No. 2025D03J0018). This work is partially supported by GDIC.}

\roles{J.T. designed and implemented the perception pipeline, conducted all velocity regression, illumination-shift, noise, and ablation experiments, built the Blender14k and Moving-MNIST benchmarks, and wrote the manuscript.
J.L. performed the MTJ device electrical characterisation, and hardware-in-the-loop measurements.
K.Y. supervised the project.}

\data{The Blender14k benchmark, its four sensor-noise variants and the Moving-MNIST task suite are provided as raw frame pairs with ground-truth annotations, archived one perturbation per file, and are openly available on Zenodo at \url{https://doi.org/10.5281/zenodo.24548592}. The pre-computed short-term-memory feature maps, the ground-truth labels and the regression network are available on GitHub at \url{https://github.com/johnfish-Tang/mtj-motion-encoder}. The calibrated thermal model of the MTJ is available from the corresponding author upon reasonable request.}

\suppdata{Supplementary material for this article is available online, containing the MTJ thermal characterisation (Fig.~S1), the derivation of the MTJ switching model, the construction details of the Blender14k and Moving-MNIST benchmarks (Tables~S1 and~S2), the detector localisation accuracy, the short-term-memory ablation (Table~S3), the direction-classification and velocity-regression training curves (Figs.~S2 and~S3), the illumination-shift and sensor-noise results (Tables~S4 and~S5), and the latency, energy and parameter measurements (Table~S6).}

\bibliographystyle{iopart-num}
\bibliography{references}

\end{document}


\begin{center}
{\Large\bfseries Supplementary Material}\\[6pt]
{\large A robust and efficient vehicle velocity estimation pipeline\\ based on short-term memory with object simplification}
\end{center}

\section*{S1. MTJ thermal characterisation}

The switching probability of the MTJ as a function of input voltage follows the sigmoid
\begin{equation}
P_{\mathrm{fire}}(V) = \frac{L}{1 + e^{-k\,(V - x_{0})}},
\label{sfire}
\end{equation}
with $L = 0.9197$, $k = 81.9593$ and a baseline midpoint $x_{0} = 0.8527$\,V, fitted to the measured baseline curve.

Joule-heating sensitisation was characterised with a pump--probe scheme: a pre-heating pulse ($0.9$\,V, $50$--$500$\,ns) is applied, the device is reset to the P state with a $20$\,ns pulse, and the switching probability is probed immediately. Increasing the pre-heating duration shifts the sigmoid midpoint $x_{0}$ to lower voltages (Fig.~S1a). Cooling recovery was measured by fixing the pre-heating pulse at $0.9$\,V / $500$\,ns and inserting a variable cooling delay of $0$--$5000$\,ns before the probe; the midpoint recovers toward its baseline value as the delay grows (Fig.~S1b). In both cases the data are fitted by Eq.~(\ref{sfire}) with $x_{0}$ as the only state variable; all other parameters are held constant.

\begin{figure}[H]
\centering
\includegraphics[width=\textwidth]{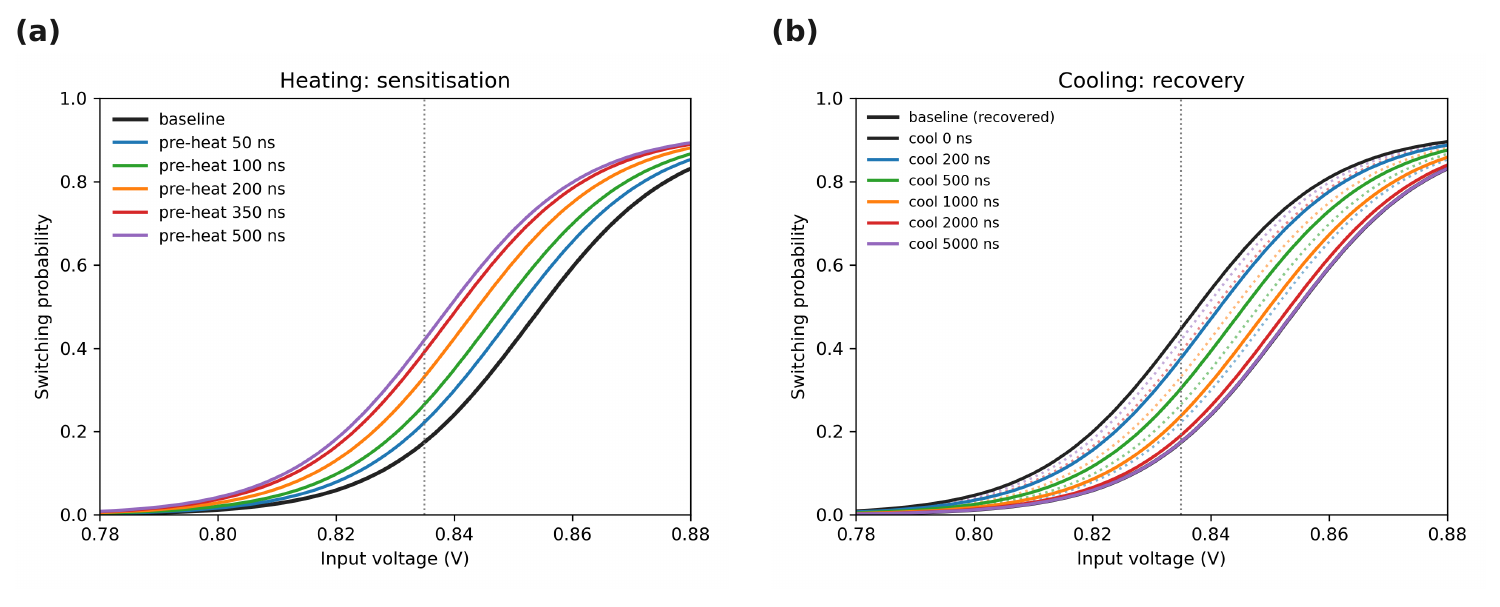}
\caption{Joule-heating sensitisation and cooling recovery of the MTJ. \textbf{(a)} Switching probability versus input voltage: the sigmoid midpoint shifts leftward as the pre-heating pulse duration increases from 50 to 500\,ns. \textbf{(b)} After a fixed 500\,ns pre-heating pulse, the midpoint recovers rightward toward the baseline as the cooling delay increases from 0 to 5000\,ns.}
\label{figS1}
\end{figure}

\section*{S2. MTJ switching-model derivation}

\subsection*{S2.1 Electrical configuration}

The MTJ and a reference resistor $R_{\mathrm{ref}}$ form a voltage divider, giving
\begin{equation}
V_{\mathrm{OUT}} = \frac{R_{\mathrm{MTJ}}}{R_{\mathrm{MTJ}} + R_{\mathrm{ref}}} \, V_{\mathrm{IN}},
\label{sdiv}
\end{equation}
where $V_{\mathrm{IN}}$ is the input voltage and $R_{\mathrm{MTJ}}$ assumes one of two discrete values---$R_{\mathrm{P}}$ in the parallel state and $R_{\mathrm{AP}}$ in the antiparallel state.
The output drives a comparator with threshold $V_{\mathrm{thr}}$, subject to
\begin{equation}
\frac{R_{\mathrm{P}}}{R_{\mathrm{P}} + R_{\mathrm{ref}}} \, V_{\mathrm{READ}}
\;<\; V_{\mathrm{thr}}
\;<\; \frac{R_{\mathrm{AP}}}{R_{\mathrm{AP}} + R_{\mathrm{ref}}} \, V_{\mathrm{READ}},
\label{sthresh}
\end{equation}
so that $V_{\mathrm{OUT}} > V_{\mathrm{thr}}$ corresponds to the AP state (firing) and $V_{\mathrm{OUT}} < V_{\mathrm{thr}}$ to the P state (non-firing).

\subsection*{S2.2 Thermal dynamics}

The temperature evolution of the MTJ is governed by two competing processes---cooling via thermal dissipation and heating via Joule dissipation:
\begin{equation}
\{\Theta_{t} - \Theta_{t-1}\}_{\mathrm{cooling}} = \Theta_{t-1}\,(\gamma - 1),
\label{scool}
\end{equation}
\begin{equation}
\{\Theta_{t} - \Theta_{t-1}\}_{\mathrm{heating}} = \alpha\,V_{\mathrm{MTJ}}^{2} + \beta\,V_{\mathrm{MTJ}},
\label{sheat}
\end{equation}
where $\Theta_{t}$ is the device temperature at time step $t$, and $\alpha$, $\beta$, and $\gamma$ are constants.
Combining Eqs.~(\ref{scool}) and~(\ref{sheat}) gives the discrete dynamics of the device:
\begin{equation}
\Theta_{t} = \gamma\,\Theta_{t-1} + \alpha\,V_{\mathrm{MTJ}}^{2} + \beta\,V_{\mathrm{MTJ}}.
\label{sdyn}
\end{equation}
The sigmoid midpoint $x_{0}(t)$ and the device temperature $\Theta_{t}$ are equivalent state variables: a shift in $\Theta_{t}$ is mapped to a corresponding shift in $x_{0}(t)$, so the firing probability in Eq.~(\ref{sfire}) is fully determined by the temperature state. Full experimental details and hardware-in-the-loop validation of these dynamics are given in Ref.~\cite{liu2025human}.

\section*{S3. Blender14k scene construction}

Each sample in the Blender14k benchmark is a pair of frames rendered with the Blender physics-based engine (EEVEE renderer, $960\times540$, 8 TAA samples, JPEG quality 90). The scene contains a vehicle object moving along its axis and a camera placed at a predefined azimuth and distance; illumination is controlled procedurally rather than by light objects---the sun is disabled and the background strength of a Hosek--Wilkie sky node is varied, so the illumination parameter $\mathcal{I}$ corresponds directly to the sky background strength.

For one sample, a target speed $v$ is drawn uniformly from $[10,33]$\,m\,s$^{-1}$, and the vehicle is displaced between the two frames by one $50$\,ms step of motion. In Blender units the displacement is
\begin{equation}
\Delta \;=\; \frac{v \cdot 0.05\,\mathrm{s}}{s_{\mathrm{unit}}},
\end{equation}
where $s_{\mathrm{unit}} = 0.008$ is the metre-to-Blender-unit scale. The vehicle is rendered at its initial location (frame~1), displaced by $\Delta$ along its axis (frame~2), and rendered again; the two images form the frame pair. For each sample the camera position and orientation, the illumination strength, the true speed, and the projected radial and tangential components ($v_r$, $v_t$) are written to a label file. The radial--tangential projection factors are fixed by the camera geometry used for each azimuth--depth configuration.

The in-domain set combines $14$ camera azimuthal angles over a forward-facing arc of $\pm150^{\circ}$ with $5$ object depths ($10$--$30$\,m), generating $200$ samples per viewpoint--depth combination and $14{,}000$ frame pairs in total; illumination is randomized in $[0.3,\,0.8]$ during generation. Out-of-domain sets are generated identically with the illumination shifted to $[1.5,\,1.8]$ (OOD-Bright) and $[0.05,\,0.1]$ (OOD-LowLight).

\section*{S4. Moving-MNIST benchmark construction}

The dataset comprises the following shape variants (Fig.~2(i--n) of the main text; the folder names used in the archived task suite are given in parentheses): a solid axis-aligned rectangle (velocity\_rect), the idealised analogue of a YOLO bounding-box crop; rectangles augmented with one to five vertical stripes (velocity\_stripe2, velocity\_stripe, velocity\_stripe3--velocity\_stripe5) or one to five horizontal stripes (velocity\_stripe\_h1--velocity\_stripe\_h5), which probe structural complexity at a fixed outer rectangle (stripes 1--2 are 2\,px wide and stripes 3--5 are 1\,px wide so that up to five stripes fit within the $28 \times 28$ grid); an ellipse (velocity\_ellipse), circle (velocity\_circle), and diamond (velocity\_diamond), which probe regular but non-rectangular geometry; and an irregular, digit-like shape (mnist). This design separates two factors---structural complexity (number of internal stripes) and contour geometry (rectangular vs.\ curved vs.\ irregular)---that jointly determine whether the inter-frame overlap pattern remains solid and connected. An LSTM-based~\cite{LSTM} regressor serves as the baseline in the second stage; the two encoders are compared on the solid rectangle, the idealised analogue of a YOLO bounding-box crop. The complete task suite is openly available on Zenodo at \texttt{https://doi.org/10.5281/zenodo.24548592}, together with the Blender14k benchmark and its sensor-noise variants.

\begin{table}[H]
\centering
\caption{Moving-MNIST shape ablation. Sparsity of the MTJ activation map and displacement-regression MAE (normalised displacement in $[-5, +5]$ pixels) across the shape variants.}
\label{tab:S1}
\begin{tabular}{llcc}
\hline
Dataset & Shape & Sparsity & MTJ MAE \\
\hline
velocity\_rect      & solid rectangle            & 72.45\% & \textbf{0.0202} \\
velocity\_ellipse   & ellipse                     & 72.19\% & 0.0660 \\
velocity\_circle    & circle                      & 74.87\% & 0.0767 \\
velocity\_diamond   & diamond                     & 71.88\% & 0.0860 \\
mnist    & irregular digit-like        & 92.21\% & 0.3645 \\
\hline
\end{tabular}
\end{table}

\begin{table}[H]
\centering
\caption{Structural-complexity ablation at a fixed outer rectangle (Moving MNIST). Sparsity and displacement-regression MAE as the number of internal stripes increases. Stripes 1--2 are 2\,px wide and stripes 3--5 are 1\,px wide, so the stripe-count axis is only approximately ordered.}
\label{tab:S2}
\begin{tabular}{llcc}
\hline
Dataset & Stripes & Sparsity & MTJ MAE \\
\hline
velocity\_rect       & 0                    & 72.45\% & \textbf{0.0202} \\
velocity\_stripe2    & 1 (vertical)        & 77.04\% & 0.0509 \\
velocity\_stripe\_h1 & 1 (horizontal)      & 75.51\% & 0.0573 \\
velocity\_stripe     & 2 (vertical)        & 81.63\% & 0.0694 \\
velocity\_stripe\_h2 & 2 (horizontal)      & 78.57\% & 0.0660 \\
velocity\_stripe3    & 3 (vertical)        & 79.34\% & 0.0647 \\
velocity\_stripe\_h3 & 3 (horizontal)      & 77.04\% & 0.0748 \\
velocity\_stripe4    & 4 (vertical)        & 81.63\% & 0.0626 \\
velocity\_stripe\_h4 & 4 (horizontal)      & 78.57\% & 0.0556 \\
velocity\_stripe5    & 5 (vertical)        & 83.93\% & 0.0592 \\
velocity\_stripe\_h5 & 5 (horizontal)      & 80.10\% & 0.0743 \\
\hline
\end{tabular}
\end{table}

\section*{S5. Detector localisation accuracy}

To quantify the detection error introduced upstream, we evaluate the YOLOv11n bounding boxes against those from YOLOv11m, a larger model treated as a pseudo-ground-truth reference. Over $15$ rounds of $100$ randomly sampled frames, the mean Intersection-over-Union (IoU) between YOLOv11n and YOLOv11m boxes is $0.9754$, with a $95\%$ confidence interval of $[0.9741,\,0.9767]$. The near-perfect agreement confirms that detection-level localisation error is well controlled when a lighter model is used, at least in idealised, in-domain conditions.

\section*{S6. Short-term-memory ablation}

We verify that the mechanism behind the MTJ encoder is indeed the thermal-memory (Joule-heating) effect rather than an artefact of the stochastic switching itself. We perform a three-way ablation on the Blender14k validation set, holding the network structure and training protocol fixed: (i) the MTJ layer operated without temperature accumulation (pure random switching, no heating), with depth retained; (ii) the thermal effect active but the depth channel removed (three-channel input $[\mathrm{MTJ}, \nabla_x, \nabla_y]$); and (iii) the full model with both thermal effect and depth.

\begin{table}[H]
\centering
\caption{Three-way ablation of the MTJ motion encoder on the Blender14k validation set. MAE values in m\,s$^{-1}$. ``w/o thermal'' denotes MTJ switching without temperature accumulation (no inter-frame heat memory); ``w/o depth'' removes the depth channel from the four-channel input. Degradation is computed relative to the full model.}
\label{tab:S3}
\begin{tabular}{lccc}
\hline
Configuration & MAE$_r$ & MAE$_t$ & Degradation ($v_r$ / $v_t$) \\
\hline
w/o thermal, with depth & 9.27 & 2.57 & $11\times$ / $4.3\times$ \\
w/o depth, with thermal & 0.967 & 0.607 & $+13\%$ / $\sim 0\%$ \\
full model (thermal + depth) & \textbf{0.84} & \textbf{0.60} & --- \\
\hline
\end{tabular}
\end{table}

The results are unambiguous (Table~\ref{tab:S3}): without the thermal-memory effect the encoder collapses---radial MAE degrades by $11\times$ (9.27 vs.\ 0.84 m\,s$^{-1}$) and tangential MAE by $4.3\times$---whereas removing depth costs only a marginal $v_r$ increase (0.84 $\rightarrow$ 0.967 m\,s$^{-1}$, $+13\%$) with essentially no effect on $v_t$ (0.607 vs.\ 0.60). This establishes that (i) the Joule-heating thermal accumulation is the \emph{core} mechanism by which motion is encoded, and (ii) depth plays an auxiliary, scale-disambiguating role rather than being the source of motion information.

\section*{S7. Training curves}

\begin{figure}[H]
\centering
\includegraphics[width=\textwidth]{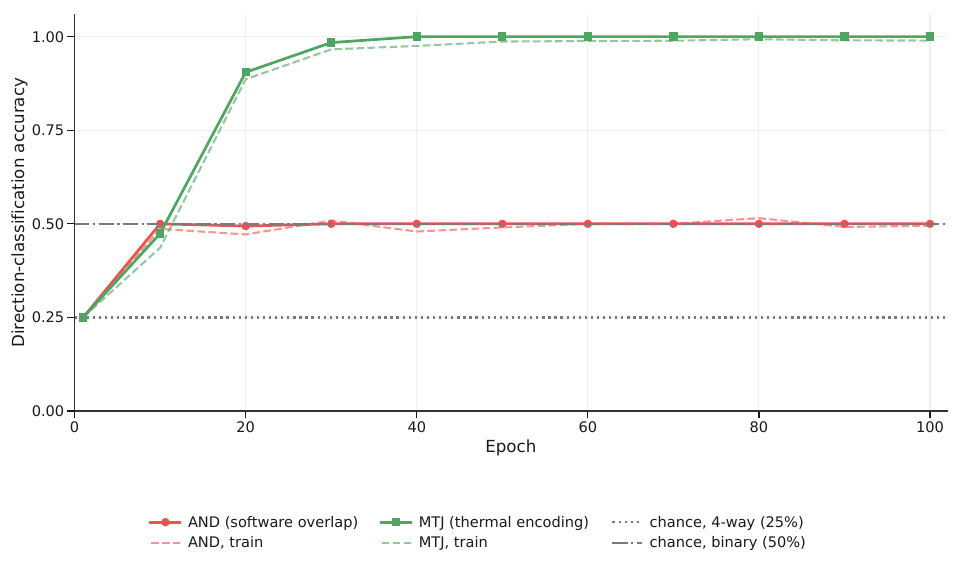}
\caption{Direction-classification training curves on the position-symmetric control dataset (Moving MNIST). Solid lines with markers are validation accuracy and dashed lines are training accuracy. The AND (software overlap) baseline plateaus at chance level, whereas the MTJ encoder converges to perfect accuracy within $\sim$40 epochs. Both chance levels are marked: the four-way chance (25\%) and the binary left/right and up/down chance (50\%).}
\label{figS2}
\end{figure}

\begin{figure}[H]
\centering
\includegraphics[width=\textwidth]{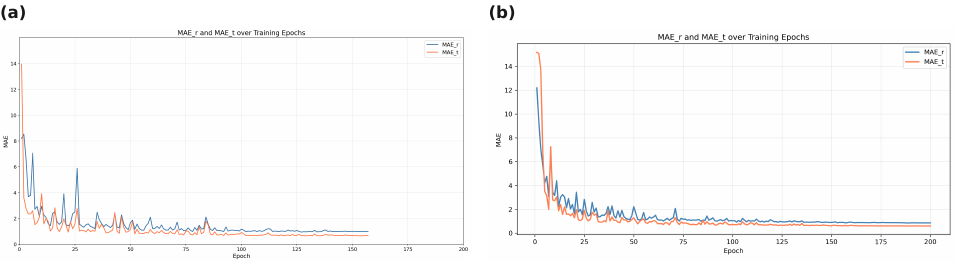}
\caption{In-domain training and validation loss curves on Blender14k. \textbf{(a)} The three-channel (without depth) Hybrid-m variant, which converges erratically with high run-to-run variance. \textbf{(b)} The four-channel (with depth) variant, which converges stably and closes the radial--tangential error gap.}
\label{figS3}
\end{figure}

\section*{S8. Illumination-shift regression results}

\begin{table}[H]
\centering
\caption{Absolute MAE (m\,s$^{-1}$) and relative degradation under illumination shift.
Percentages indicate change from ID to the respective OOD condition.}
\label{tab:S4}
\begin{tabular}{lccccc}
\hline
& \multicolumn{3}{c}{Absolute MAE (m\,s$^{-1}$)} & \multicolumn{2}{c}{ID $\to$ OOD degradation} \\
\cline{2-6}
Pipeline & ID & Bright & LowLight & Bright & LowLight \\
\hline
\multicolumn{6}{c}{Radial velocity $v_r$} \\
RAFT                     & 0.41 & 2.07 & 2.08 & +405\% & +407\% \\
MTJ + YOLOv11n           & 0.84 & 1.43 & 1.84 & +70\%  & +119\% \\
MTJ + YOLOv11m  & 0.84 & 1.21 & 1.57 & +44\%  & +87\% \\
\hline
\multicolumn{6}{c}{Tangential velocity $v_t$} \\
RAFT                     & 0.39 & 0.70 & 0.83 & +79\%  & +113\% \\
MTJ + YOLOv11n           & 0.60 & 0.60 & 0.72 & 0\%    & +20\% \\
MTJ + YOLOv11m  & 0.60 & 0.60 & 0.77 & 0\%    & +28\% \\
\hline
\end{tabular}
\end{table}

\section*{S9. Sensor-noise regression results}

\begin{table}[H]
\centering
\caption{Velocity regression under sensor noise. MAE values in m\,s$^{-1}$.}
\label{tab:S5}
\begin{tabular}{lcccccc}
\hline
Perturbation & MTJ $v_r$ & MTJ $v_t$ & RAFT $v_r$ & RAFT $v_t$ & $v_r$ ratio & $v_t$ ratio \\
\hline
Gaussian ($\sigma=0.04$) & 3.306 & 1.047 & 6.135  & 7.065  & 1.86 & 6.75 \\
Gaussian ($\sigma=0.08$) & 3.293 & 1.090 & 9.871  & 10.070 & 3.00 & 9.24 \\
Gaussian ($\sigma=0.12$) & 4.523 & 1.474 & 11.266 & 11.039 & 2.49 & 7.49 \\
Speckle (0.15)           & 3.228 & 1.050 & 6.821  & 7.771  & 2.11 & 7.40 \\
Shot (1)                 & 3.280 & 1.058 & 5.460  & 6.260  & 1.66 & 5.92 \\
Impulse (0.05)           & 4.958 & 1.830 & 12.349 & 11.737 & 2.49 & 6.41 \\
\hline
\end{tabular}
\end{table}

\section*{S10. Latency, energy and parameter count}

\begin{table}[H]
\centering
\caption{Latency, energy per frame, and parameter count.
All neural-network components (YOLO, Regressor, RAFT) are measured on the same GPU.
MTJ device energy is the theoretical switching energy of the MTJ array.}
\label{tab:S6}
\begin{tabular}{lcc}
\hline
& MTJ pipeline & RAFT pipeline \\
\hline
\multicolumn{3}{c}{Latency (ms)} \\
\hline
YOLO / RAFT                      & 24.09 & 36.25 \\
Regressor                        & 4.66  & 1.49 \\
\hline
End-to-end                       & 28.75 & 37.95 \\
\hline
\multicolumn{3}{c}{Energy per frame} \\
\hline
GPU energy (YOLO $+$ Regressor)  & 99.65\,mJ & 392.49\,mJ \\
MTJ device energy                & 0.53\,$\mu$J (theoretical) & --- \\
\hline
\multicolumn{3}{c}{Other} \\
\hline
MTJ activation rate / sparsity   & 5.79\% / 94.21\% & --- \\
Total NN parameters              & 3.12\,M & 5.85\,M \\
\hline
\end{tabular}
\end{table}

\bibliographystyle{iopart-num}
\bibliography{references}